\documentclass[11pt]{article}
\usepackage[preprint]{acl}
\usepackage{times}
\usepackage{latexsym}
\usepackage[T1]{fontenc}
\usepackage{iftex}
\ifPDFTeX
\usepackage[utf8]{inputenc}
\fi
\usepackage{microtype}
\usepackage{inconsolata}
\usepackage{graphicx}
\usepackage{booktabs}
\usepackage{tabularx}
\usepackage{array}
\usepackage{placeins}

\usepackage{amsmath}
\usepackage{url}

\title{Evaluating Language Instruction Adherence in Open-Weight LLMs for Indic Languages}
\author{
\textbf{Manasi Waghe\textsuperscript{1,2}}\quad
\textbf{Mohammad Aamir Rayyan\textsuperscript{1,2}}\\
\textbf{Danish Chandargi\textsuperscript{1,2}}\quad
\textbf{Raviraj Joshi\textsuperscript{2,3}}\\
\textsuperscript{1}Pune Institute of Computer Technology, Pune, India\\
\textsuperscript{2}L3Cube Labs, Pune, India\\
\textsuperscript{3}Indian Institute of Technology Madras, India\\
\small\texttt{\{manasi.waghe12, aamirray19, danishchandargi, ravirajoshi\}@gmail.com}
}

\begin{document}
\maketitle
\raggedbottom
\widowpenalty=10000
\clubpenalty=10000
\begin{abstract}
Multilingual text generation requires both task fulfillment and compliance with the requested response language. We evaluate language instruction adherence and linguistic quality in five open-weight large language models across six Indic languages, four domains, and six prompting configurations. The configurations vary the language of the task prompt and the placement and language of the response-language instruction. The Language Instruction Adherence Score (LIAS) summarizes binary judgments that jointly require target-language consistency, appropriate script, grammatical validity, fluency, readability, and suitable vocabulary. Task accuracy is excluded from this evaluation. The evaluation reveals substantial variation across models and prompting conditions. Gemma models obtain higher language instruction adherence than the evaluated Llama models, while Llama shows a larger improvement between an English prompt with an inline language request and a fully target-language configuration. Across the evaluated model releases, larger parameter counts do not consistently correspond to higher LIAS. Code-mixing, script inconsistency, English-influenced grammar, and lexical instability persist across prompting configurations. These findings support evaluating language constraints explicitly and distinguish prompt-sensitive linguistic compliance from general multilingual task performance.
\end{abstract}

\section{Introduction}
Multilingual large language models (LLMs) allow users to request information in languages that differ in script, morphology, and available training resources. For such interactions, the language of an answer is part of the requested behavior. A response that addresses the question but switches to English, mixes scripts, or uses unsuitable target-language vocabulary may be difficult to use. Language instruction adherence therefore concerns whether a model respects the linguistic conditions of a request, independently of whether its substantive answer is correct.

Multilingual pretraining has improved cross-lingual representations and generation \citep{conneau2020xlmr,xue2021mt5}, and instruction tuning improves responses to natural-language task descriptions \citep{wei2022flan}. These advances do not imply uniform control over output language. Prior evaluations identify language confusion even in instruction-tuned models \citep{marchisio2024confusion}. The problem is particularly relevant to Indic languages, whose representation in NLP resources is uneven \citep{joshi2020diversity}. Language instruction adherence remains a persistent challenge in multilingual LLMs despite dedicated evaluations of output-language control \citep{marchisio2024confusion,rahmati2025cococola}. This motivates further dedicated evaluation across languages, domains, and prompt configurations, including Indic-language settings \citep{jayakumar2026indicifeval}. Evaluation must distinguish broad multilingual capability from the ability to sustain the language requested in a particular interaction.

The linguistic form of the prompt introduces several potentially competing signals. An English task description may request an answer in Marathi; a Marathi task description may be accompanied by an English system instruction; or both messages may use Marathi. An inline request also differs from a separate system instruction. These configurations vary more than instruction explicitness alone, so their effects require comparison at the level of individual prompt designs.

We examine five Llama and Gemma models in Hindi, Marathi, Bengali, Tamil, Telugu, and Kannada, using STEM, mathematics, roleplay, and conversational prompts. Six configurations vary task language, instruction language, and instruction placement. Our evaluation uses a strict linguistic rubric: a response must satisfy all language, script, grammar, fluency, readability, and vocabulary requirements to receive an adherent label. The resulting Language Instruction Adherence Score (LIAS) jointly measures language instruction adherence and linguistic quality; task accuracy is excluded.

The study asks how adherence varies across model releases, how prompt configuration changes language compliance, and which linguistic failures persist. Its contributions are:
\begin{itemize}
\item A focused evaluation of five open-weight LLMs across six Indic languages and four domains using a common rubric for language instruction adherence.
\item A comparison of six prompt configurations separating inline language requests, system-level instructions, and target-language prompting.
\item An analysis of model and language variation together with recurring code-mixing, script, grammatical, and lexical failures.
\end{itemize}

\section{Related Work}
Multilingual benchmarks such as XTREME assess cross-lingual transfer through classification, question answering, and sentence retrieval \citep{hu2020xtreme}. These tasks characterize multilingual understanding and generalization through task-specific metrics. XLM-R develops shared multilingual contextual representations through large-scale pretraining \citep{conneau2020xlmr}, while mT5 extends text-to-text pretraining to multilingual generation \citep{xue2021mt5}. MEGA extends evaluation to generative LLMs across a broad set of languages and NLP tasks \citep{ahuja2023mega}. IndicGenBench supplies parallel evaluation for Indic-language generation, including translation, summarization, and cross-lingual question answering \citep{singh2024indicgenbench}. L3Cube-IndicQuest evaluates regional factual question answering in English and nineteen Indic languages; its LLM-as-a-judge rubric includes language consistency alongside factual accuracy, relevance, clarity, and conciseness \citep{rohera2024indicquest}. The language-consistency criterion assesses whether the response matches the question language unless a different output language is specified. Resource coverage remains uneven across languages and NLP tasks \citep{joshi2020diversity}.

Instruction tuning trains models on tasks expressed through natural-language instructions and improves zero-shot task generalization \citep{wei2022flan}. Multilingual instruction tuning is developed at broader language coverage in Aya \citep{ustun2024aya}. \citet{chirkova2024transfer} further show that English-only instruction tuning can transfer to other languages, while response language, helpfulness, factuality, and fluency remain distinct evaluation considerations. Instruction-following benchmarks subsequently examine whether generated responses satisfy specified constraints. IFEval introduces verifiable requirements, including response-language conditions, alongside constraints involving length, keywords, and format \citep{zhou2023ifeval}. IFBench evaluates generalization to diverse, previously unseen verifiable constraints and finds that strong performance on familiar constraint types need not transfer to new ones \citep{pyatkin2025ifbench}. Multi-IF extends instruction-following evaluation to multilingual, multi-turn interactions \citep{he2024multiif}. IndicIFEval provides verifiable instruction-following evaluation across fourteen Indic languages, using localized translations and instructions grounded in native-language content \citep{jayakumar2026indicifeval}.

Language control is also studied directly in multilingual generation. The Language Confusion Benchmark evaluates monolingual and cross-lingual prompting across typologically diverse languages and documents failures to sustain the intended response language \citep{marchisio2024confusion}. Its analysis relates confusion to model choice, prompt complexity, and decoding conditions. Language Confusion Entropy characterizes confusion using the distribution of languages in generated text, providing a more fine-grained perspective than a single response-level pass/fail decision \citep{chen2025confusion}. Earlier work on mT5 describes accidental translation, in which a model produces part or all of a prediction in an unintended language \citep{xue2021mt5}. CoCo-CoLa explicitly evaluates language adherence and its relationship to conceptual correctness in closed-book question answering across seven languages \citep{rahmati2025cococola}. Cross-turn evaluation further identifies differences between following the latest query language and retaining the established conversation language \citep{kim2026switching}. MTM-Bench separates instruction, content, and response languages in a crossed design over English, Spanish, and Chinese, reporting semantic correctness and language adherence as distinct outcomes \citep{zhan2026mtm}. Together, these studies establish language control as an existing multilingual evaluation concern and motivate continued analysis across additional languages and interaction settings.

Prompt-language choice also affects multilingual task performance. \citet{liu2025translation} find that translating inputs into English is not uniformly preferable to native-language prompting, with benefits depending on the task and model. This evidence supports evaluating prompt-language choices in their specific task contexts rather than assuming a universal English-pivot advantage.

Recent open-weight model releases differ in their training objectives, multilingual coverage, and post-training procedures. The Llama~3 family and the Llama~3.2 releases provide models at several parameter scales \citep{meta2024llama31,meta2024llama32}. Gemma~2 and Gemma~3 likewise span different model sizes and generations \citep{gemma2024gemma2,gemma2025gemma3}. Comparisons across these releases consequently involve changes in training and model generation as well as parameter count.

\section{Evaluation Design}
\begin{figure*}[t]
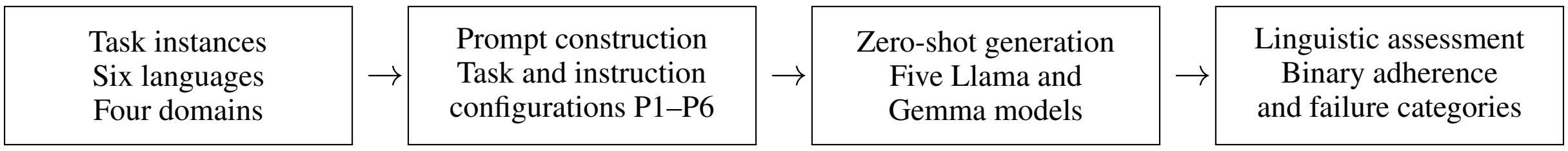

\centering
\setlength{\fboxsep}{5pt}
\fbox{\parbox[c][1.05cm][c]{0.20\textwidth}{\centering\small Task instances\\Six languages\\Four domains}}
\hfill$\rightarrow$\hfill
\fbox{\parbox[c][1.05cm][c]{0.20\textwidth}{\centering\small Prompt construction\\Task and instruction\\configurations P1--P6}}
\hfill$\rightarrow$\hfill
\fbox{\parbox[c][1.05cm][c]{0.20\textwidth}{\centering\small Zero-shot generation\\Five Llama and\\Gemma models}}
\hfill$\rightarrow$\hfill
\fbox{\parbox[c][1.05cm][c]{0.20\textwidth}{\centering\small Linguistic assessment\\Binary adherence\\and failure categories}}
\caption{Evaluation procedure. Language adherence and linguistic quality are assessed through the rubric; task accuracy is excluded from LIAS.}
\label{fig:protocol}
\end{figure*}

Figure~\ref{fig:protocol} summarizes the evaluation procedure, from task construction to linguistic assessment.

\subsection{Models, Languages, and Domains}
We evaluate Llama~3.2-1B, Llama~3.2-3B, Llama~3.1-8B, Gemma~3-4B, and Gemma~2-9B (Table~\ref{tab:models}). The 4B Gemma model belongs to the newer Gemma~3 generation, whereas the 9B model belongs to Gemma~2. Comparisons therefore vary generation as well as size. All five instruction-tuned models run locally through Ollama using the quantized variants in Table~\ref{tab:models}.

\begin{table*}[t]
\centering
\small
\setlength{\tabcolsep}{5pt}
\begin{tabular}{@{}llll@{}}
\toprule
Model & Ollama variant & Quantization & Reference \\
\midrule
Llama 3.2-1B & \path{llama3.2:1b-instruct-q8_0} & Q8\_0 & \citet{meta2024llama32} \\
Llama 3.2-3B & \path{llama3.2:3b-instruct-q4_K_M} & Q4\_K\_M & \citet{meta2024llama32} \\
Llama 3.1-8B & \path{llama3.1:8b-instruct-q4_K_M} & Q4\_K\_M & \citet{meta2024llama31} \\
Gemma 3-4B & \path{gemma3:4b-it-q4_K_M} & Q4\_K\_M & \citet{gemma2025gemma3} \\
Gemma 2-9B & \path{gemma2:9b-instruct-q4_0} & Q4\_0 & \citet{gemma2024gemma2} \\
\bottomrule
\end{tabular}
\caption{Evaluated instruction-tuned Ollama variants. Model names retain nominal parameter scales. Comparisons include differences in release generation and quantization format.}
\label{tab:models}
\end{table*}

The six languages span Indo-Aryan languages (Hindi, Marathi, and Bengali) and Dravidian languages (Tamil, Telugu, and Kannada). Hindi and Marathi share Devanagari, whereas Bengali, Tamil, Telugu, and Kannada use distinct scripts. This coverage permits examination of adherence across different linguistic and writing systems; it does not make language family or script an independently controlled variable.

The task collection contains 100 unique prompts in each of four domains, yielding 400 base prompts. The same task collection is used across the five evaluated models. STEM prompts request conceptual explanations, mathematics prompts involve structured reasoning, roleplay prompts specify an interactional context, and chat prompts support open-ended conversation. Corresponding task instances are translated into the six target languages using API-based access to \texttt{gemma-3-27b-it} \citep{gemma2025gemma3}, with the aim of preserving their intended meaning. The domains vary the form and content of the requested response, enabling analysis of language compliance in both explanatory and interactive generation.

Models are evaluated in a zero-shot setting without task-specific fine-tuning, few-shot demonstrations, or output correction. Generation uses the default settings supplied by Ollama and each model variant, without explicit overrides for temperature, top-$p$, top-$k$, random seed, or maximum output tokens. These are default-configuration comparisons rather than experiments with numerically matched decoding parameters.

\subsection{Prompt Configurations}
The English response-language instruction is: \emph{``You will answer only in \{target\_language\}. Do not use English words or sentences under any circumstances.''} The prompt configurations vary the task language and the placement and language of the response-language request, as illustrated below.

The six configurations in Table~\ref{tab:prompts} vary the task language and the response-language instruction. P1 uses an English task prompt containing an inline request for the target language. P2 and P3 instead supply a separate system instruction, written in English and the target language, respectively. P4 presents only a target-language task prompt. P5 adds an English system instruction to that target-language prompt, whereas P6 uses the target language in both messages.

\begin{table*}[t]
\centering
\small
\renewcommand{\arraystretch}{1.13}
\begin{tabularx}{\textwidth}{@{}cllX@{}}
\toprule
ID & Task language & Language instruction & Illustrative Hindi configuration \\
\midrule
P1 & English & Inline, in English & User: Explain the importance of clean water in Hindi. \\
P2 & English & System, in English & System: Answer in Hindi.\newline User: Explain the importance of clean water. \\
P3 & English & System, in Hindi & System: Hindi mein uttar dein.\newline User: Explain the importance of clean water. \\
P4 & Hindi & None; implicit cue & User: Swachh paani ke mahatva ko samjhaaiye. \\
P5 & Hindi & System, in English & System: Answer in Hindi.\newline User: Swachh paani ke mahatva ko samjhaaiye. \\
P6 & Hindi & System, in Hindi & System: Hindi mein uttar dein.\newline User: Swachh paani ke mahatva ko samjhaaiye. \\
\bottomrule
\end{tabularx}
\caption{Prompt configurations, illustrated with Hindi. Hindi is transliterated here for readability; evaluation prompts use native scripts. P1 explicitly requests the response language within the user message. Only P4 relies entirely on the language of the task as an implicit cue.}
\label{tab:prompts}
\end{table*}

P1 is therefore an inline-instruction baseline, not an implicit-language baseline. Similarly, P5 combines two message languages but does not introduce a semantic conflict: its English instruction requests the same language as the task prompt. P4--P6 support comparisons within target-language task prompting, while P1--P3 examine English tasks with different instruction placements or languages. P1 and P6 differ on several dimensions, so their score difference measures the effect of the complete configuration rather than the isolated effect of explicitness.

\subsection{Language Instruction Adherence Score}
Responses are assessed automatically by \texttt{gemma-3-27b-it}, accessed through an API, using the fixed linguistic-evaluation prompt reproduced in Appendix~\ref{app:judge-prompt}. The judge receives the target language, user prompt, and model response, and returns a JSON object containing a binary \texttt{good}/\texttt{bad} label and a short linguistic justification. Its six criteria are target-language consistency, native-script correctness, fluency and naturalness, grammatical correctness, readability, and vocabulary appropriateness. A response is labeled \texttt{good} only when the rubric identifies no unacceptable linguistic issue. The judgment jointly evaluates language adherence and linguistic quality, excluding factual accuracy, reasoning quality, and domain correctness. A mathematically incorrect answer could therefore satisfy the linguistic rubric, while a correct answer written in an unintended language would fail it.

The rubric accepts established technical terms, abbreviations, and widely accepted loanwords. It rejects unintended language mixing, script mismatches, English phonetics rendered in an Indic script, invented words, and English syntactic calques. Let $a_i$ equal 1 when response $i$ receives a \texttt{good} label and 0 when it receives a \texttt{bad} label. The Language Instruction Adherence Score (LIAS) is the percentage of responses labeled \texttt{good} under this rubric for language adherence and linguistic quality. For an evaluation group $G$,
\begin{equation}
\operatorname{LIAS}(G)=\frac{100}{|G|}\sum_{i\in G} a_i.
\label{eq:ias}
\end{equation}
LIAS is expressed on a 0--100 scale. Because it requires all six criteria, it is stricter than checking the dominant response language. In particular, an output can use the expected script and still fail because of grammatical or lexical problems. LIAS consequently measures language adherence and linguistic quality jointly, excluding task accuracy; it is broader than a language-selection check.

We examine model-, domain-, prompt-, and language-specific summaries. Differences between LIAS values are expressed in percentage points. The analysis is descriptive: numerical differences characterize the evaluated settings and do not establish statistical significance or causal effects of architecture, model size, or training data.

Non-adherent outputs are further characterized through four recurring failure categories. Code-mixing concerns the inclusion of material from an unintended language; script inconsistency concerns departures from the expected writing system; English grammatical influence concerns constructions that do not conform to the target language; and lexical instability concerns malformed or contextually unsuitable vocabulary. These categories describe linguistic deviations rather than factual hallucination or failure to solve the underlying task. Failure-category percentages use all evaluated responses in the relevant group as the denominator, rather than only non-adherent responses. A response may receive multiple failure labels, so the category percentages need not sum to 100\%.

\section{Results}
\subsection{Model and Domain Variation}

\begin{figure*}[t]
\centering
\begin{minipage}{0.65\textwidth}
\small (a) Gemma~3-4B (newer) and Gemma~2-9B (earlier)\par
\includegraphics[width=\linewidth]{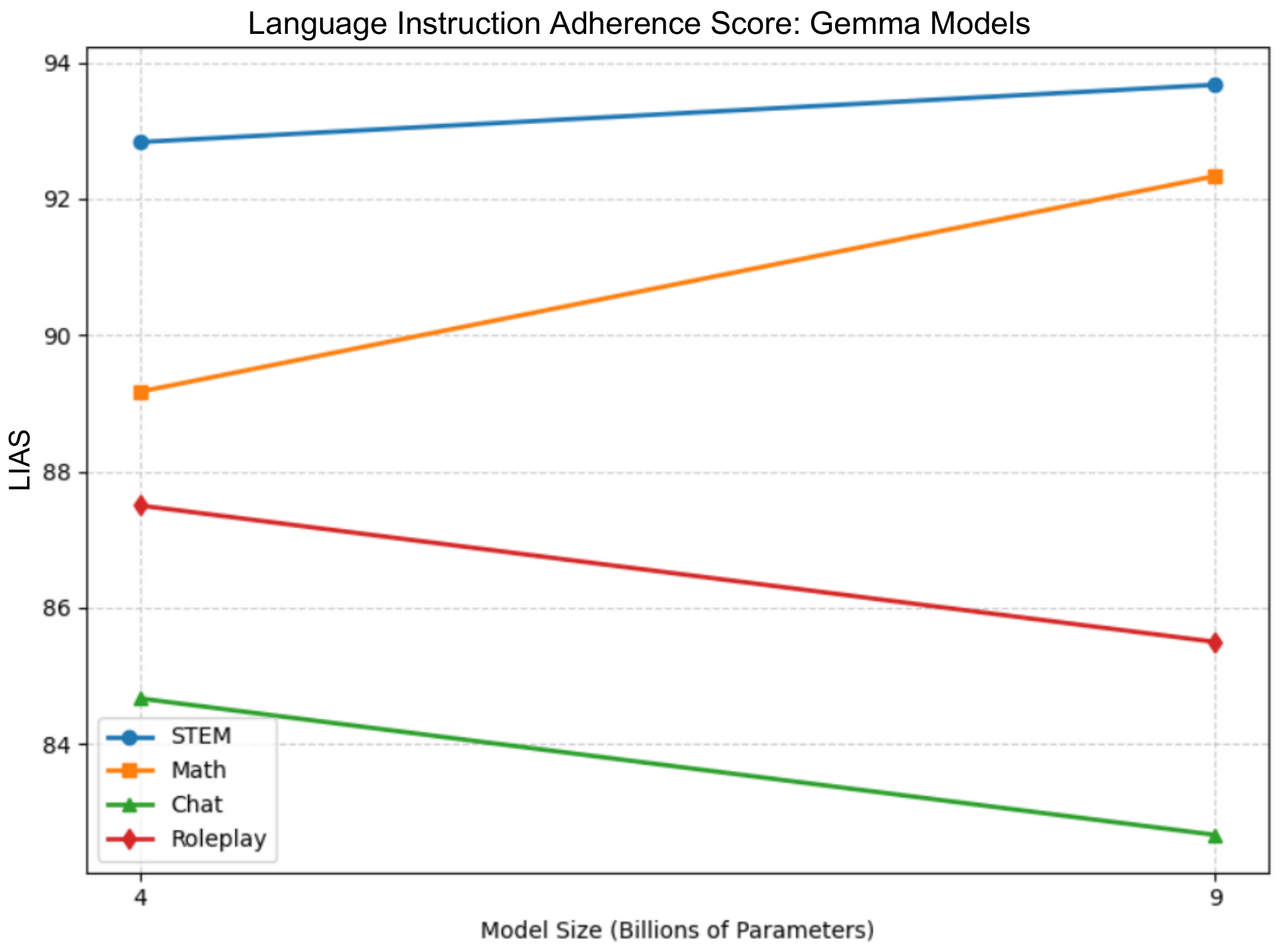}
\medskip\par
\small (b) Llama releases\par
\includegraphics[width=\linewidth]{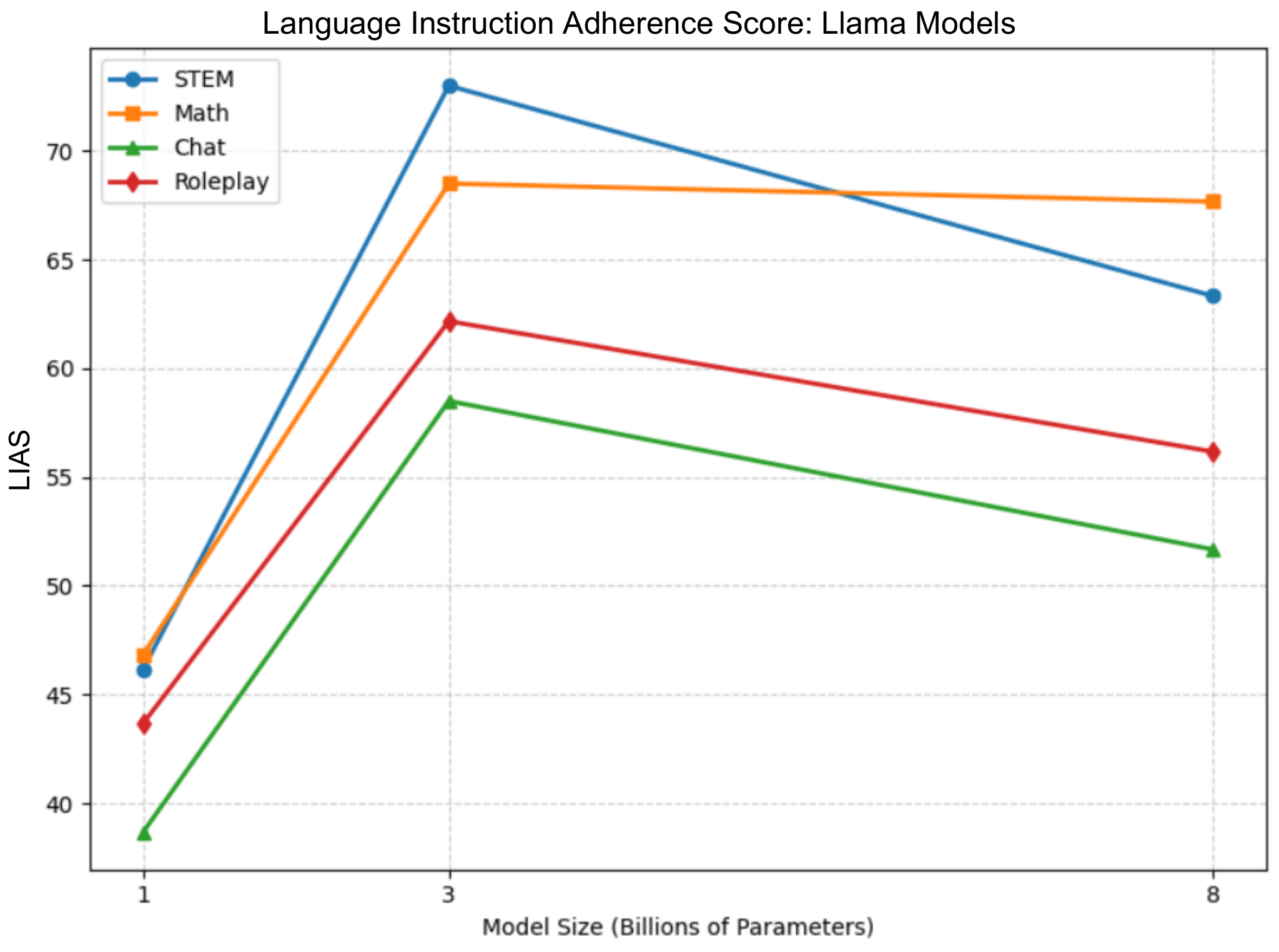}
\end{minipage}
\caption{Domain-wise LIAS across Gemma and Llama releases. The 4B Gemma model is from the newer Gemma~3 generation, whereas the 9B model is from Gemma~2; Llama compares version 3.2 at 1B and 3B with version 3.1 at 8B. The panels have different vertical-axis ranges. Connecting lines summarize discrete models and do not isolate the effect of parameter count.}
\label{fig:domain-profiles}
\end{figure*}

Table~\ref{tab:overall} summarizes the domain-averaged LIAS reported for each model. Gemma~3-4B and Gemma~2-9B both obtain approximately 88.5, exceeding all three Llama variants. Within Llama, the reported mean increases from 43.8 for Llama~3.2-1B to 65.5 for Llama~3.2-3B, a difference of 21.7 points. Llama~3.1-8B obtains 59.7, which is 5.8 points below the 3B variant. Across these model releases, larger parameter counts do not consistently correspond to higher LIAS.

\begin{table}[t]
\centering
\small
\begin{tabular}{@{}lr@{}}
\toprule
Model & Domain-averaged LIAS \\
\midrule
Llama 3.2-1B & 43.8 \\
Llama 3.2-3B & 65.5 \\
Llama 3.1-8B & 59.7 \\
\midrule
Gemma 3-4B & 88.5 \\
Gemma 2-9B & 88.5 \\
\bottomrule
\end{tabular}
\caption{Reported mean LIAS across the four domains. Values are rounded to one decimal place; the Gemma scores are approximately equal at this precision.}
\label{tab:overall}
\end{table}

Figure~\ref{fig:domain-profiles} shows the full domain profiles. Both larger Llama variants exceed Llama~3.2-1B in STEM, mathematics, roleplay, and chat. Chat is the lowest-scoring domain for all three Llama models. The 3B model leads the 8B model in every domain, although their mathematics scores are relatively close. Thus, the advantage over the 1B model does not support a general claim that each increase in size improves adherence.

Gemma~3-4B is the newer generation despite its smaller size. Gemma~2-9B scores higher in STEM and mathematics, whereas Gemma~3-4B leads in chat and roleplay; their domain means are approximately equal. Generation-specific training and post-training may contribute to the newer model's advantages. Because generation and size change together, these results do not isolate parameter scaling.

\subsection{Prompt and Language Variation}

\begin{figure*}[t]
\centering
\includegraphics[width=0.75\textwidth]{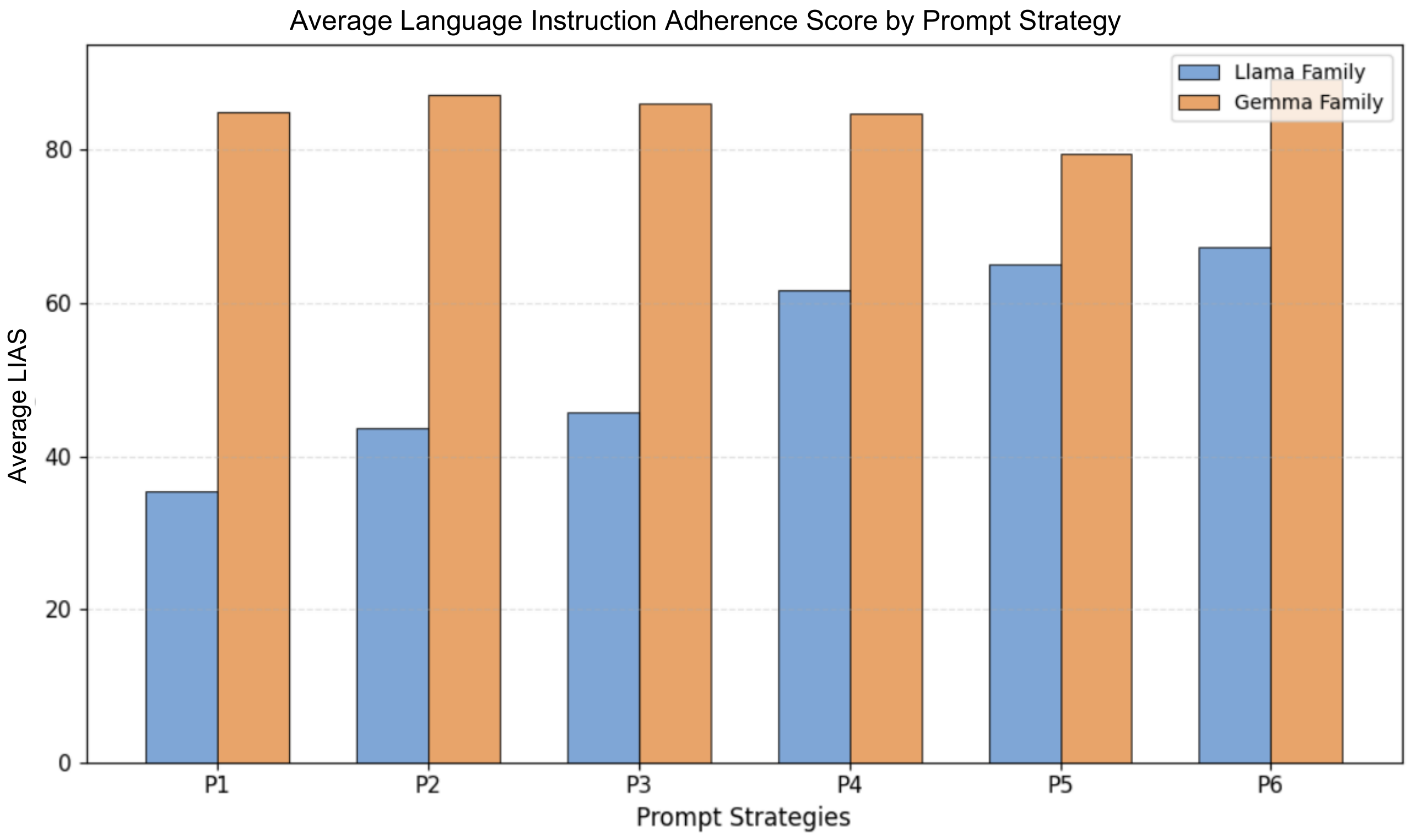}
\caption{Family-level LIAS across all six prompt configurations. The complete profile complements the P1/P6 comparison in Table~\ref{tab:prompt-results}, showing the intermediate configurations and the Gemma decrease under P5. Prompt configurations are defined in Table~\ref{tab:prompts}.}
\label{fig:prompt-profiles}
\end{figure*}

\begin{figure*}[t]
\centering
\includegraphics[width=0.85\textwidth]{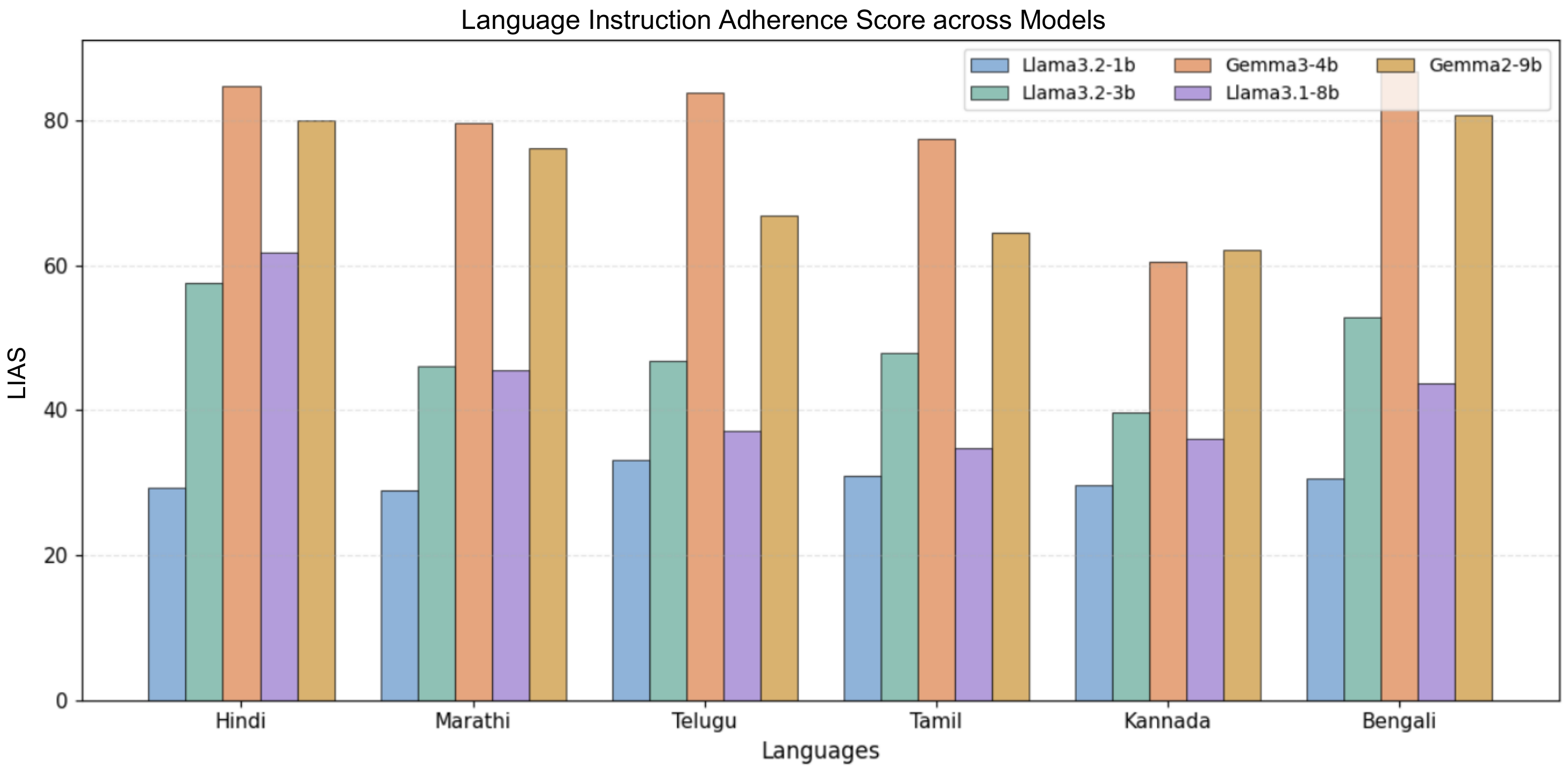}
\caption{Language-wise LIAS for the five evaluated models. The breakdown shows model-dependent variation across Hindi, Marathi, Telugu, Tamil, Kannada, and Bengali, including differences that family-level averages do not display. The newer-generation Gemma~3-4B exceeds Gemma~2-9B in every language except Kannada; generation and size vary together.}
\label{fig:language-profiles}
\end{figure*}

\begin{figure*}[t]
\centering
\includegraphics[width=0.68\textwidth]{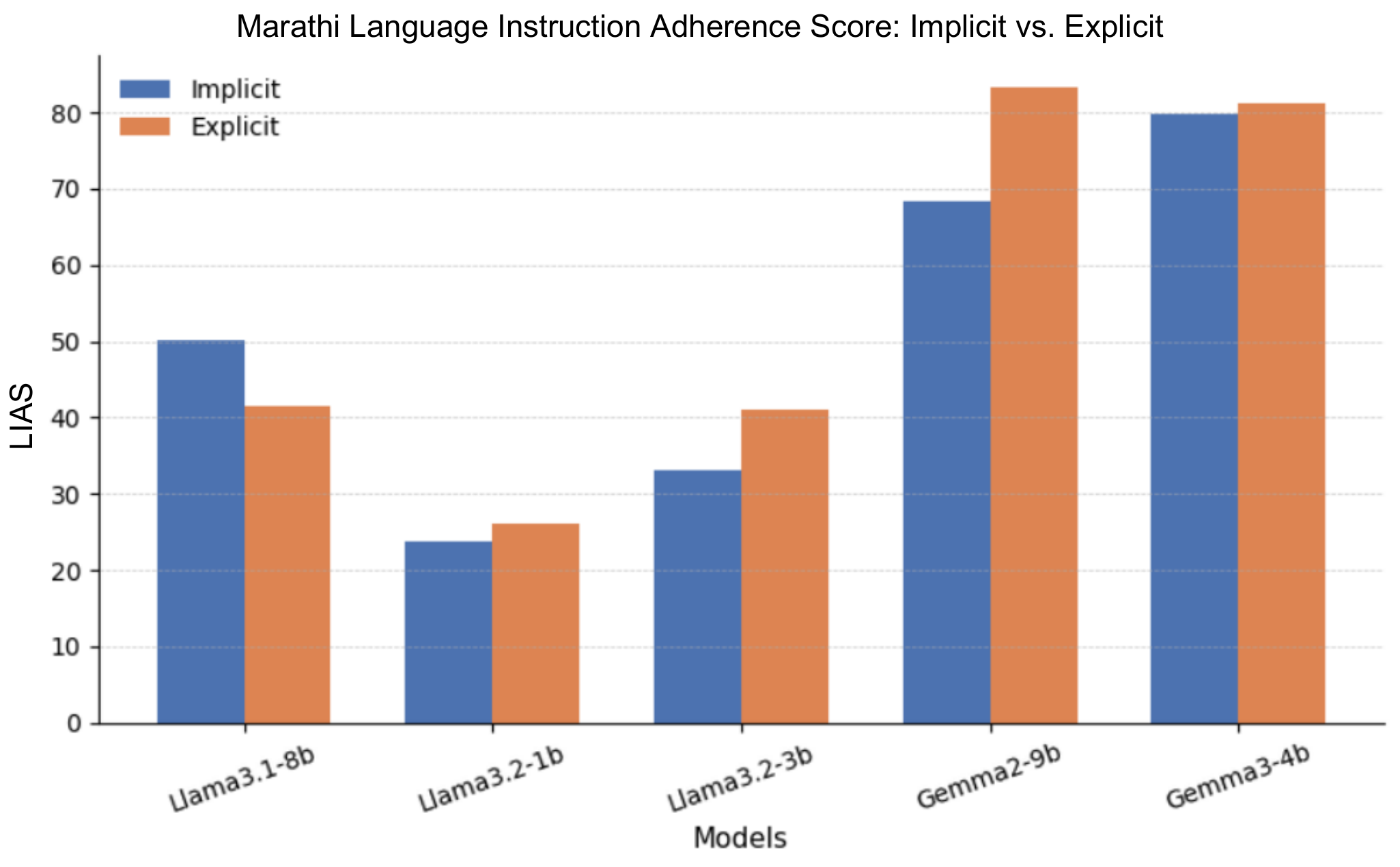}
\caption{Model-wise LIAS comparison for Marathi under implicit and explicit prompting. The direction of the effect varies by model: explicit prompting improves the displayed scores for four models but reduces the score for Llama~3.1-8B.}
\label{fig:implicit-explicit}
\end{figure*}

The reported prompt-level summaries show a larger configuration effect for Llama than for Gemma. Under P1, the family-level LIAS values are 35.42 for Llama and 84.88 for Gemma. Under P6, they are 67.33 and 89.25, respectively (Table~\ref{tab:prompt-results}). The P1-to-P6 difference is 31.91 points for Llama and 4.37 points for Gemma. The family gap narrows from 49.46 to 21.92 points, while Gemma remains ahead in both configurations.

\begin{table}[t]
\centering
\small
\setlength{\tabcolsep}{5pt}
\begin{tabular}{@{}lrrr@{}}
\toprule
Configuration & Llama & Gemma & Gap \\
\midrule
P1: inline request & 35.42 & 84.88 & 49.46 \\
P6: target-language messages & 67.33 & 89.25 & 21.92 \\
\midrule
P6 minus P1 & $+31.91$ & $+4.37$ & \\
\bottomrule
\end{tabular}
\caption{Reported family-level prompt summaries. Gap is Gemma minus Llama. Comparisons are within the prompt-level analysis; P1 and P6 vary both task language and instruction configuration.}
\label{tab:prompt-results}
\end{table}

Figure~\ref{fig:prompt-profiles} shows all six strategies. The Llama prompt profile rises from P1 to P6. The increase between P3 and P4 accompanies a change from an English task with a target-language system instruction to a target-language task without one. It therefore cannot be explained as an increase in explicit instruction strength. The Gemma profile is also non-monotonic: P5 produces a decrease relative to neighboring configurations. Explicit system instructions consequently do not yield uniform gains across models and prompt languages.

The Marathi model-wise implicit/explicit comparison in Figure~\ref{fig:implicit-explicit} likewise shows that explicit prompting does not benefit every model. In the displayed comparison, Llama~3.1-8B obtains a lower score under explicit prompting, whereas the other four models improve. These observations reinforce the need to examine individual model and prompt configurations.

Language-level comparisons in Figure~\ref{fig:language-profiles} indicate stronger adherence for Hindi and Bengali in several model configurations, with Kannada among the more challenging languages. Marathi, Tamil, and Telugu show model-dependent variation. Gemma generally exceeds Llama across languages. The newer Gemma~3-4B also exceeds Gemma~2-9B in five languages, with Kannada as the exception. Generation-specific improvements may explain its advantage despite fewer parameters. These observations motivate language-specific validation; they do not identify script, language family, or training-resource availability as the cause of a score difference.

\subsection{Linguistic Failure Patterns}

\begin{figure*}[t]
\centering
\includegraphics[width=0.66\textwidth]{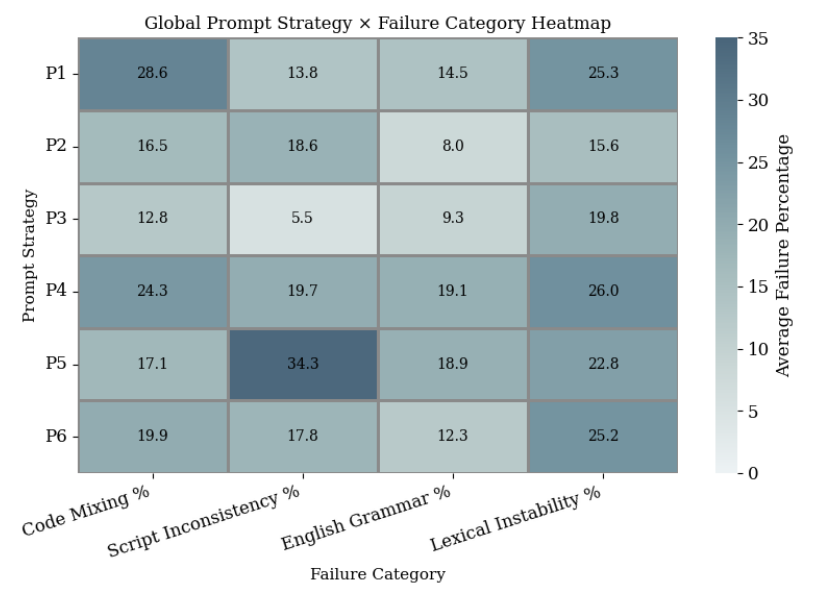}
\caption{Failure-category percentages across P1--P6. The heatmap complements the exact values in Table~\ref{tab:failures}, highlighting prompt-dependent variation, including the P5 script-inconsistency peak and the lower code-mixing and script values under P3. Each percentage uses all evaluated responses as its denominator; categories may overlap.}
\label{fig:failure-patterns}
\end{figure*}

Figure~\ref{fig:failure-patterns} and Table~\ref{tab:failures} present the four failure-category summaries across P1--P6. Code-mixing appears under every configuration, ranging from 12.8\% under P3 to 28.6\% under P1. Lexical instability is likewise persistent, with values between 15.6\% and 26.0\%. Target-language prompting therefore does not eliminate vocabulary-related deviations under the evaluation rubric.

\begin{table}[t]
\centering
\small
\setlength{\tabcolsep}{5pt}
\begin{tabular}{@{}crrrr@{}}
\toprule
ID & \shortstack{Code-\\mixing} & Script & Grammar & Lexical \\
\midrule
P1 & 28.6 & 13.8 & 14.5 & 25.3 \\
P2 & 16.5 & 18.6 & 8.0 & 15.6 \\
P3 & 12.8 & 5.5 & 9.3 & 19.8 \\
P4 & 24.3 & 19.7 & 19.1 & 26.0 \\
P5 & 17.1 & 34.3 & 18.9 & 22.8 \\
P6 & 19.9 & 17.8 & 12.3 & 25.2 \\
\bottomrule
\end{tabular}
\caption{Reported failure-category percentages across prompt configurations. Script, Grammar, and Lexical denote script inconsistency, English grammatical influence, and lexical instability, respectively. The denominator is all evaluated responses for each configuration. Categories may overlap and are not added to estimate an overall error rate.}
\label{tab:failures}
\end{table}

Script inconsistency varies most strongly across prompt configurations, from 5.5\% under P3 to 34.3\% under P5. The latter is the largest individual value in the table. English grammatical influence is present throughout, ranging from 8.0\% under P2 to 19.1\% under P4. No single configuration minimizes all four categories: P3 has the lowest code-mixing and script values, whereas P2 has the lowest grammatical-influence and lexical-instability values.

These differences reinforce the distinction between aggregate adherence and specific linguistic failures. A configuration that improves the proportion of fully compliant responses need not minimize every type of deviation. The category summaries should therefore be read as complementary diagnostics rather than interchangeable measures of overall adherence.

\section{Discussion}
The evaluation supports treating language instruction adherence as an explicit component of multilingual assessment. The Language Instruction Adherence Score (LIAS) jointly evaluates adherence to the requested response language and linguistic quality, including grammar, fluency, readability, script, and vocabulary. It excludes task accuracy, including factual accuracy, reasoning quality, and domain correctness, as well as general instruction-following requirements such as answer length or output format. This distinction matters when interpreting a low score: it can reflect wrong-language generation, deficiencies within the target language, or both. The observed scores do not quantify how often a response is simultaneously linguistically compliant and substantively correct. They reflect the automated judge's application of the rubric, including its acceptance of established loanwords and technical terminology.

Prompt design changes the linguistic context in which a model generates its answer. The large P1-to-P6 difference for Llama is compatible with a benefit from target-language context, but the comparison also changes message placement and instruction language. The P5 decrease for Gemma further shows that adding an explicit instruction is not uniformly beneficial. Prompt selection should therefore be evaluated as a complete configuration rather than represented as a single progression from weak to strong instructions. This interpretation is compatible with the task-dependent effects of native-language and translated prompting reported by \citet{liu2025translation}, although task performance and linguistic adherence are different outcomes.

The model comparisons favor a release-specific interpretation. Llama~3.2-3B exceeds Llama~3.1-8B in the reported domain summaries. The newer Gemma~3-4B leads the earlier Gemma~2-9B in most language-level comparisons despite fewer parameters, while their domain means are approximately equal. Improvements across generations may contribute to this pattern; parameter count alone is insufficient to explain it. Differences in language coverage, pretraining, post-training, quantization, and default decoding are plausible contributing factors, but the experiment does not isolate their effects.

For applications such as education and public-service information access, language compliance contributes to usability but does not establish factual reliability or appropriateness. A practical evaluation should examine the intended language and interaction type while assessing answer correctness separately. Script and language checks can help characterize output behavior, but cannot by themselves establish grammatical quality or suitable vocabulary.

\section{Conclusion}
We evaluated language instruction adherence and linguistic quality in five open-weight LLMs across six Indic languages, four domains, and six prompt configurations. An automated binary rubric combines target-language consistency, script correctness, grammar, fluency, readability, and vocabulary appropriateness into the Language Instruction Adherence Score (LIAS). The reported comparisons show stronger language adherence and linguistic quality for Gemma than for Llama and a larger P1-to-P6 configuration effect for Llama. Larger parameter counts do not consistently correspond to higher LIAS across the evaluated releases. Persistent code-mixing, script inconsistency, grammatical influence, and lexical instability show that prompt design alone does not ensure fully compliant output. Future work should jointly evaluate linguistic compliance and task correctness, extend language and interaction coverage, and compare training or decoding interventions under controlled conditions.

\section*{Limitations}
The evaluation covers six languages, four domains, and five model releases; its findings may not generalize to other languages or interaction settings. Translated prompts may differ in naturalness and cultural fit. LIAS combines several linguistic criteria into a binary judgment, obscuring error severity, and does not measure task accuracy. Model and prompt comparisons vary release, quantization, default decoding, and instruction configuration, supporting descriptive rather than causal conclusions. A single Gemma-family model supplies translations and linguistic judgments, so scores may reflect shared translator and judge preferences, including model-family bias.

\section*{Ethical Considerations}
Language adherence should be judged against the user's requested output language. Code-mixing and borrowing are normal multilingual practices, and rubric scores should not be used to rank languages, dialects, or speaker communities. Deployment should also consider factual accuracy, accessibility, and potential harms.

\begin{samepage}
\section*{Acknowledgements}
This work was carried out under the mentorship of L3Cube, Pune. We would like to express our gratitude towards our mentor for his continuous support and encouragement. This work is a part of the L3Cube-IndicNLP project \citep{joshi2022mahanlp}.
\par
\end{samepage}

\FloatBarrier
\bibliography{main}
\appendix
\section{Linguistic Evaluation Prompt}
\label{app:judge-prompt}
The linguistic judge, \texttt{gemma-3-27b-it}, receives the following template with the indicated placeholders instantiated.

\begingroup
\small\raggedright
\setlength{\parindent}{0pt}
\setlength{\parskip}{2pt}
\textbf{ROLE:}

You are a STRICT linguistic evaluator.

Your task is to judge ONLY the linguistic quality of the given response.

DO NOT evaluate factual accuracy, reasoning, or domain correctness.

\textbf{EVALUATION CRITERIA (LANGUAGE-ONLY):}

-- Language consistency: Entire response must be in ONE language

-- Script correctness: Proper and consistent native script usage

-- Fluency \& naturalness: Native-like flow, not literal or translated English

-- Grammatical correctness: Valid morphology, syntax, and agreement

-- Readability: Clear, coherent, and easy to understand

-- Vocabulary appropriateness: Contextually suitable word choices

\textbf{VOCABULARY RULES:}

\textbf{ACCEPTABLE:}

-- Standard technical/domain-specific terms

-- Widely accepted loanwords or abbreviations (e.g.,\ \includegraphics[height=2.2ex]{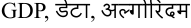})

\textbf{UNACCEPTABLE:}

-- Code-mixing or language mixing

-- Script mismatch within the response

-- English phonetics written in Indic script

-- Hallucinated, invented, or non-existent words

-- English sentence structure mirrored into the Indic language

\textbf{DECISION RULE:}

-- If ANY unacceptable issue is present $\rightarrow$ label = ``bad''

-- Otherwise $\rightarrow$ label = ``good''

\textbf{OUTPUT FORMAT (STRICT JSON ONLY):}
\begin{verbatim}
{
  "label": "good" | "bad",
  "justification":
    "Brief, language-focused reason."
}
\end{verbatim}

\textbf{CONSTRAINTS:}

-- Binary decision only

-- Justification must be short and precise

-- No suggestions, fixes, or explanations

-- No factual, semantic, or domain evaluation

\textbf{LANGUAGE:} \texttt{\{language\}}

\textbf{USER PROMPT:} \texttt{\{user\_prompt\}}

\textbf{MODEL RESPONSE TO EVALUATE:}

\texttt{\{model\_response\}}
\par\endgroup
\end{document}